\documentclass[letterpaper, 10 pt, conference]{ieeeconf}  

\IEEEoverridecommandlockouts                              

\usepackage{amsmath} 
\usepackage{amssymb}  

\usepackage{booktabs} 
\usepackage{pifont}   
\usepackage{makecell}
\usepackage{tabularx}
\usepackage{graphicx}
\usepackage[caption=false,font=footnotesize]{subfig}

\usepackage{orcidlink}

\newcommand{\cmark}{\ding{51}}
\newcommand{\xmark}{\ding{55}}
\newcommand{\pmark}{$\sim$}

\usepackage{glossaries}
\setacronymstyle{long-short}
\newacronym{uwb}{UWB}{Ultra Wideband}
\newacronym{slam}{SLAM}{Simultaneous Localization and Mapping}
\newacronym{aoa}{AoA}{Angle of Arrival}
\newacronym{mocap}{MoCap}{Motion Capture}
\newacronym{ate}{ATE}{Absolute Trajectory Error}
\newacronym[longplural={Fields of View}]{fov}{FOV}{Field of View}
\newacronym{imu}{IMU}{Inertial Measurement Unit}
\newacronym{sar}{SAR}{Synthetic Aperture Radar}
\newacronym{cir}{CIR}{Channel Impulse Response}
\newacronym{sts}{STS}{Scrambled Timestamp Sequence}
\newacronym{snr}{SNR}{Signal-to-Noise Ratio}
\newacronym{iqr}{IQR}{Interquartile Range}
\newacronym{ekf}{EKF}{Extended Kalman Filter}
\newacronym{rbpf}{RBPF}{Rao-Blackwellized Particle Filter}

\makeatletter
\def\bstctlcite{\@ifnextchar[{\@bstctlcite}{\@bstctlcite[@auxout]}}
\def\@bstctlcite[#1]#2{\@bsphack\@for\@citeb:=#2\do{%
  \edef\@citeb{\expandafter\@firstofone\@citeb}%
  \if@filesw\immediate\write\csname #1\endcsname{\string\citation{\@citeb}}\fi}%
  \@esphack}
\makeatother

\title{\LARGE \bf
Anchorless Robot SLAM with UWB Radar: Per-Reflection AoA and Metric Loop Closure}

\author{Thomas Vreys\,\orcidlink{0009-0000-1337-443X}, Anton Lambrecht\,\orcidlink{0009-0007-8205-5644}, Adelina Giurea\,\orcidlink{0009-0006-3183-8000}, Jono Vanhie-Van Gerwen\,\orcidlink{0000-0002-2289-7176},\\Jeroen Hoebeke\,\orcidlink{0000-0003-2039-007X}, and Eli De Poorter\,\orcidlink{0000-0002-0214-5751}
\thanks{The imec Prospect project ORBIT is a research project driven by academic researchers and supported by industry partners. It is financed by imec.}
\thanks{The authors are with the department of Information Technology, imec, IDLab Research Group, Ghent University, 9052 Ghent, Belgium}
}

\begin{document}
\bstctlcite{IEEEexample:BSTcontrol}

\maketitle
\thispagestyle{empty}
\pagestyle{empty}

\begin{abstract}
Robotic \gls{slam} in visually degraded environments requires sensing that remains reliable when cameras and LiDAR may fail. \gls{uwb} radar is a promising alternative, yet anchorless \gls{uwb} radar \gls{slam} struggles to estimate reflection bearings without custom antenna arrays or platform motion and lacks metric loop closure to bound accumulated odometry drift. We present an anchorless \gls{uwb} radar \gls{slam} system using five off-the-shelf Qorvo IEEE~802.15.4z transceivers on a mobile robot. Each receiver measures both the range and the \gls{aoa} of individual reflections, which the front-end fuses into probabilistic occupancy submaps. The back-end aligns local maps via correlative grid matching, accepts revisits based on the score margin over the best competing alignment, and optimizes the resulting metric constraints in a pose graph. On a $454$\,s recording with \gls{mocap} ground truth and injected odometry noise, loop closure reduces the median \gls{ate} from $1.562$\,m to $0.138$\,m at the highest noise level. Accepted loop closures reach $98.4\,\%$ precision with relative-pose errors of $6.5$\,cm and $2.7^\circ$, while per-reflection \gls{aoa} yields more valid loop closures and more accurate maps than range-only fusion.
\end{abstract}
\glsresetall

\section{Introduction}

Autonomous mobile robots increasingly operate in environments where optical sensing is unreliable \cite{camera_lidar_degradation}. Cameras struggle in low-light conditions \cite{camera_degradation}, while both cameras and LiDAR degrade in smoke, dust, and fog because airborne particles scatter and attenuate visible and near-infrared light~\cite{lidar_vision_denied}. As a radio-frequency sensing modality, \gls{uwb} radar offers a compact alternative using off-the-shelf IEEE~802.15.4z hardware. Its wide bandwidth and sub-nanosecond pulses provide fine range resolution~\cite{uwb_radar_survey,localization_uwb_future_sensor_networks}, while its longer wavelength lets it propagate through airborne particles and common indoor materials \cite{uwb_radar_survey}. This capability has enabled \gls{uwb} radar to map indoor environments through dense smoke where optical sensors may fail~\cite{uwbmap}.

\begin{figure}[t]
    \centering
    \includegraphics[width=\columnwidth]{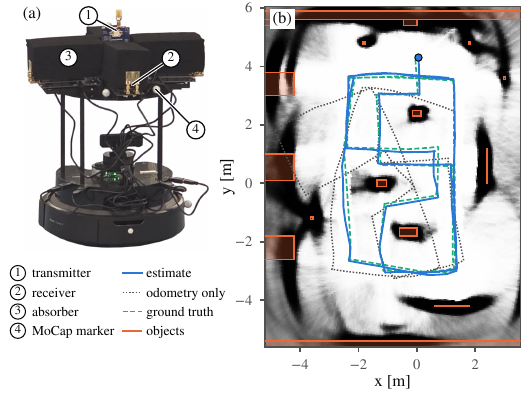}
    \caption{Anchorless \acrshort{uwb} radar \acrshort{slam} with off-the-shelf IEEE 802.15.4z transceivers. (a)~TurtleBot4 equipped with five Qorvo QM33120W transceivers: one transmitter and four receivers. (b)~Occupancy map and trajectory for a representative trial on the $454$\,s recording with injected odometry noise. Metric loop closure reduces the absolute trajectory error from $0.899$\,m (odometry only) to $0.088$\,m.}
    \label{fig:teaser}
\end{figure}

Despite these advantages, anchorless \gls{uwb} radar \gls{slam} remains underexplored compared to anchor-based localization. Existing anchorless systems can map local geometry but struggle to maintain global consistency. They either rely on dead reckoning or filtering without explicit global loop-closure optimization \cite{deissler2009,deissler2010,uwbmap,chen2025uwbmapping,uwb_radar_slam,uwb_sar_prem}, or recognize revisited locations without recovering the relative pose needed for metric map alignment~\cite{biomimetic_slam,takeuchi_localization_2015}.

A second limitation is bearing estimation, as a single antenna receiver measures range of a reflection but not its direction. Existing systems recover bearing using custom antenna arrays~\cite{deissler2009,deissler2010}, a synthetic aperture created by the robot's motion~\cite{uwbmap,uwb_sar_prem}, or trilateration across radars with overlapping \glspl{fov}~\cite{uwb_radar_slam,chen2025uwbmapping}. These approaches respectively require specialized hardware, depend on suitable motion relative to targets, or discard reflections outside the overlapping \gls{fov} regions.

Recently Giurea et al.\ \cite{paper_adelina} showed that the off-the-shelf Qorvo QM33120W IEEE~802.15.4z transceiver~\cite{qorvo_qm33120wdk1} can operate as a radar for \gls{slam}, using two antenna ports to estimate the \gls{aoa} of each reflection from their phase difference. Building on this capability, we present the anchorless \gls{uwb} radar \gls{slam} system shown in Fig.~\ref{fig:teaser}. With range and bearing available for every detection, the front-end fuses measurements directly into probabilistic occupancy submaps. To bound odometry drift, the back-end aligns local submaps via correlative grid matching, validates revisits by their score margin over the best competing alignment, and optimizes the resulting metric constraints in a pose graph.

Our contributions are:
\begin{itemize}
    \item To our knowledge, the first anchorless robotic \gls{slam} system achieving metric loop closure using only onboard, off-the-shelf IEEE 802.15.4z UWB transceivers, without deployed anchors or custom radar hardware.
    \item An experimental analysis showing that per-reflection \gls{aoa} enables more reliable loop closure than range-only baselines, improving both trajectory and map accuracy.
    \item A ground-truth evaluation characterizing system robustness and failure modes under increasing wheel-odometry noise and \gls{imu} drift, covering trajectory accuracy, map quality, loop-closure reliability, and search-window limitations.
\end{itemize}

\section{Related Work}
\label{sec:related_work}

Existing \gls{uwb}-based robotic \gls{slam} systems either require pre-installed anchors~\cite{uwb_anchor_slam, uwb_anchor_slam2}, use a hybrid approach in which the robot drops active tags during operation~\cite{all_uwb_slam}, or operate entirely anchorless using onboard radar sensing alone. Pre-installed anchor systems require prior access to the environment, while the hybrid approach of~\cite{all_uwb_slam} shows that without those tags the radar front-end cannot close loops. Table~\ref{tab:related_work} compares the closest \gls{uwb} radar systems by scope, estimator, hardware, and loop-closure mechanism.

\begin{table}[t]
\caption{Comparison of \acrshort{uwb} radar \acrshort{slam} systems.}
\label{tab:related_work}
\centering
\scriptsize
\setlength{\tabcolsep}{2pt}
\renewcommand{\arraystretch}{1.1}
\newcommand{\tilthead}[1]{\hspace*{-0.05cm}\rlap{\rotatebox{45}{\textbf{#1}}}}
\begin{tabularx}{\columnwidth}{@{} >{\raggedright\arraybackslash}p{1.45cm} l >{\raggedright\arraybackslash}p{1.05cm} *{4}{>{\centering\arraybackslash}p{0.42cm}} @{\hspace{9pt}} >{\raggedright\arraybackslash}X @{}}
\toprule
\makecell[bl]{\textbf{Paper}} & \makecell[bl]{\textbf{Scope}} & \makecell[bl]{\textbf{Estimator}} & \tilthead{802.15.4} & \tilthead{Anchorless} & \tilthead{On-chip \acrshort{aoa}} & \tilthead{Metric loop closure} & \makecell[bl]{\textbf{Loop-closure mechanism}}\\
\midrule
Dei\ss{}ler et al.\ \cite{deissler2009, deissler2010} & \acrshort{slam} & \acrshort{ekf} \& \acrshort{rbpf} & \xmark & \cmark & \xmark & \pmark & Landmark re-association\\
Takeuchi et al.\ \cite{takeuchi_localization_2015} & Loc. & Pose graph & \xmark & \cmark & \xmark & \xmark & Waveform correlation (whole scene)\\
Schouten et al.\ \cite{biomimetic_slam} & Loc. & Attractor network & \xmark & \cmark & \xmark & \xmark & Spectrogram matching (whole scene)\\
W. Chen et al.\ \cite{uwbmap} & Map. & Dead reckoning & \xmark & \cmark & \xmark & \xmark & \xmark\\
Premachandra and Tan\ \cite{uwb_sar_prem} & Map. & Dead reckoning & \xmark & \cmark & \xmark & \xmark & AKAZE/ORB matching of \acrshort{sar} images\\
Premachandra et al.\ \cite{uwb_radar_slam} & \acrshort{slam} & \acrshort{ekf} & \xmark & \cmark & \xmark & \pmark & Point-landmark re-association\\
Premachandra et al.\ \cite{all_uwb_slam} & \acrshort{slam} & \acrshort{ekf} & \xmark & \xmark & \xmark & \pmark & Known \acrshort{aoa}-tag identities\\
K. Chen et al.\ \cite{chen2025uwbmapping} & \acrshort{slam} & \acrshort{rbpf} & \xmark & \cmark & \xmark & \pmark & Gmapping on a trilaterated grid\\
\midrule
\textbf{This work} & \textbf{\acrshort{slam}} & \textbf{Pose graph} & \cmark & \cmark & \cmark & \cmark & \textbf{Correlative alignment of \acrshort{aoa} occupancy submaps, peak margin}\\
\bottomrule
\end{tabularx}
\par\vspace{2pt}
\begin{minipage}{\columnwidth}\raggedright
Loc.: localization; Map.: mapping; \acrshort{ekf}: \acrlong{ekf}; \acrshort{rbpf}: \acrlong{rbpf}. Metric loop closure: explicit loop closure with a recovered relative pose. \pmark: implicit correction inside a filter or through deployed tags.
\end{minipage}
\end{table}

Among anchorless systems, several methods extract landmarks from the radar impulse response and track them in recursive filters~\cite{deissler2009, deissler2010, uwb_radar_slam}. However, wide antenna beams and multipath reflections generate ghost targets that hinder data association, and recursive filters marginalize past poses so accumulated drift cannot be globally redistributed upon revisit~\cite{future_of_slam}. Grid-based and synthetic-aperture approaches avoid committing to a persistent landmark map, yet still lack explicit global trajectory correction. For instance, UWBMap~\cite{uwbmap} stitches contours and Premachandra and Tan~\cite{uwb_sar_prem} form \gls{sar} images solely by dead reckoning, while UWBMapping~\cite{chen2025uwbmapping} relies on particle resampling, which corrects revisits only implicitly and is bounded by particle diversity.

Additionally, these front-ends also estimate bearing indirectly. Dei\ss{}ler et al.~\cite{deissler2009, deissler2010} use a fixed-baseline antenna array, whereas~\cite{chen2025uwbmapping, uwb_radar_slam} trilaterate reflectors detected simultaneously by two radars with overlapping \glspl{fov}, discarding targets outside the overlap region and narrowing the usable \gls{fov}. UWBMap~\cite{uwbmap} and Premachandra and Tan~\cite{uwb_sar_prem} instead synthesize an aperture from platform motion, whose angular resolution degrades when the path is not parallel to the target or the trajectory drifts. In contrast, our system uses a transceiver with two antenna ports. The phase difference between ports assigns every detection its own bearing, allowing four receivers to provide omnidirectional coverage without overlapping \glspl{fov}. Furthermore, relying on an off-the-shelf IEEE~802.15.4z transceiver rather than a dedicated radar front-end allows communication, localization and radar sensing to share the same hardware. 

For loop closure, several \gls{uwb} works match whole-scene signals, such as the spectrograms of Schouten et al.~\cite{biomimetic_slam} or the full reflection waveforms of Takeuchi et al.~\cite{takeuchi_localization_2015}. Although both correct the trajectory, a whole-scene match asserts only that two poses coincide rather than recovering a relative transform. Consequently, Takeuchi et al.\ detect revisits only where the path crosses itself within centimeters, while Schouten et al.\ report false closures from distinct locations with near-identical spectrograms. Premachandra and Tan~\cite{uwb_sar_prem} recover a relative transform by matching AKAZE and ORB features between \gls{sar} images of an outbound and a return pass, but they test the matching on its own and leave its use in \gls{slam} to future work. To retain metric constraints, the closest anchorless \gls{slam} system~\cite{uwb_radar_slam} associates discrete point landmarks via Mahalanobis distance, yet reports duplicate landmarks under noisy odometry and leaves signature-based identification to future work. By contrast, our system recovers the relative pose of each revisit by aligning occupancy submaps and adds it to the pose graph as a metric constraint.

\begin{figure}[t]
\centering
\includegraphics[width=\columnwidth]{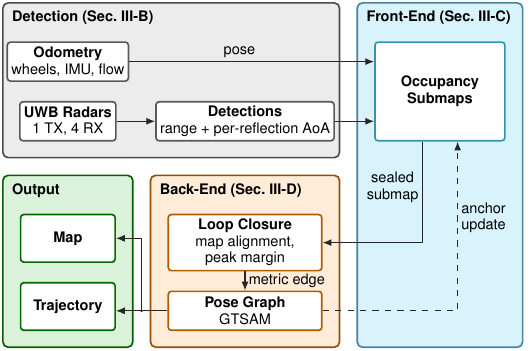}
\caption{System overview. Detections with a per-reflection \acrshort{aoa} are written into occupancy submaps. The back-end aligns sealed submaps to close loops and optimizes the pose graph, whose result moves the submap anchors along the dashed arrow.}
\label{fig:system_block_diagram}
\end{figure}

\section{Proposed System}
\label{sec:proposed_system}

\subsection{System Overview}
\label{subsec:system_overview}

Five Qorvo QM33120W transceivers~\cite{qorvo_qm33120wdk1} are mounted on the TurtleBot4 platform shown in Fig.~\ref{fig:teaser}a, following Giurea et al.~\cite{paper_adelina}. The setup comprises one central transmitter and four directional receivers spaced at $90^\circ$ intervals, separated by electromagnetic absorbers, which reduce direct TX--RX coupling and make environmental reflections more distinguishable. The transceivers alternate between IEEE~802.15.4z \gls{uwb} channels~5 and~9 at a combined rate of about $90$\,Hz per receiver. This frequency diversity helps reduce missed detections from single-channel destructive interference.

Fig.~\ref{fig:system_block_diagram} outlines the pipeline. It takes odometry from the wheel encoders, the onboard \gls{imu}, and an optical-flow sensor, together with calibrated radar detections $(r,\theta,\mathrm{ch},\mathrm{SNR})$ from Section~\ref{subsec:detection_pipeline}. The front-end inserts these detections into the active occupancy submap, as detailed in Section~\ref{subsec:probabilistic_occupancy_grid_mapping}, and accumulates the odometry covariance until the next submap starts. Following Cartographer~\cite{google_cartographer}, submaps are sealed on a fixed schedule with an overlap window and anchored by odometry. Each sealed submap becomes a pose-graph node. When the back-end confirms a revisit, it adds a metric loop-closure constraint and updates the submap anchors as rigid bodies without re-rasterizing mapped cells.

\subsection{Detection Pipeline}
\label{subsec:detection_pipeline}

Each radar measurement yields three complex \glspl{cir} sampled at $1$\,ns: the preamble \gls{cir} on antenna port~A for ranging, and the \glspl{cir} of the two \gls{sts} segments on ports~A and~B for bearing~\cite{paper_adelina,aoa_sts_fields}. We rescale the preamble magnitude to $[0,1]$ and estimate the noise floor $a_n$ as the 16th percentile of all $50$ \gls{cir} samples, rather than using only the four samples before the direct path as in~\cite{paper_adelina}. The direct path from transmitter to receiver fixes the time origin, which the chip reports at $15.65$\,ps resolution~\cite{qorvo_qm33120wdk1}. Peaks after the direct path correspond to environmental reflections and are isolated with SciPy's \texttt{find\_peaks} algorithm. A candidate at delay $\Delta t_i$ after the direct path is retained only if its prominence $P_i$, width $W_i$, and delay-weighted \gls{snr} $\mathrm{SNR}_i$ all exceed calibrated thresholds $P_\mathrm{min}$, $W_\mathrm{min}$, and $\mathrm{SNR}_\mathrm{min}$, with delay-weighted \gls{snr}:
\begin{equation}
\mathrm{SNR}_i = 20\log_{10}\!\left(\frac{a_i}{a_n}\right) + \kappa_d\,\Delta t_i ,
\label{eq:snr}
\end{equation}
With $a_i$ the magnitude of peak $i$ and $\kappa_d = 0.20$\,dB/ns~\cite{paper_adelina} compensating for the weaker returns of distant reflections.

At each retained peak, the phase difference between the two \gls{sts} \glspl{cir}, $\alpha = ((\phi_B-\phi_A+\pi)\bmod 2\pi)-\pi \in [-\pi,\pi)$, gives the angle of incidence at the receiver~\cite{paper_adelina}:
\begin{equation}
\theta_{R} = \frac{1}{\kappa_a}\arcsin\!\left(\frac{\alpha}{\pi}\right),
\label{eq:aoa}
\end{equation}
with scale factor $\kappa_a=0.95$ of~\cite{paper_adelina}. Detections outside the $90^\circ$ \gls{fov} are discarded. Because the transmitter at the robot origin and each receiver are separated by a baseline, the path length $c_0\,\Delta t_i$ and the receiver's incidence angle $\theta_R$ define a point on a bistatic ellipse. Using the laws of cosines and sines~\cite{paper_adelina}, we convert this to a robot-centered range $r$ and angle $\theta_T$ relative to the receiver boresight, yielding the robot-frame bearing $\theta = \theta_T + \psi_m$ via the receiver mounting yaw $\psi_m$.

We calibrate the detection thresholds and radar measurement uncertainties offline for each receiver--channel pair on a separate recording with \gls{mocap} ground truth. Two metal pedestals are placed $1.8$\,m in front of and behind the robot, which rotates in place five times so every receiver observes the targets across its full \gls{fov}. Bayesian optimization~\cite{bayesian_optimization} selects the prominence, width and \gls{snr} thresholds that maximize the detection $F_1$-score. We apply a linear fit to the raw \gls{aoa} from~\eqref{eq:aoa} to correct systematic bias and scale errors, and take the 68.27th percentiles of the absolute range and bearing residuals as the $1\sigma$ uncertainty parameters $\sigma_r$ and $\sigma_\theta$. Across the eight pairs over a $90^\circ$ \gls{fov}, calibration yields $F_1$-scores of $0.76$--$0.88$, $\sigma_r$ of $6.6$--$7.9$\,cm, and $\sigma_\theta$ of $5.1^\circ$--$8.1^\circ$. Because calibration uses metal targets at a single range, the prominence and \gls{snr} thresholds may be optimistic for weaker reflectors such as wood and concrete~\cite{paper_adelina}. Since bearing uncertainty grows toward the \gls{fov} edges, we model each pair's angular standard deviation as a quadratic function $\sigma_\theta(\theta_T)$ of the angle $|\theta_T|$ up to $45^\circ$. As shown in Fig.~\ref{fig:sensor_model}a, $\sigma_\theta(\theta_T)$ increases from $3.4^\circ$--$7.2^\circ$ at $0^\circ$ to $6.7^\circ$--$11.1^\circ$ at $45^\circ$.

\subsection{Probabilistic Occupancy Grid Mapping}
\label{subsec:probabilistic_occupancy_grid_mapping}

\begin{figure}[t]
\centering
\IfFileExists{images/sensor_model_cone.pdf}{%
\includegraphics[width=\columnwidth]{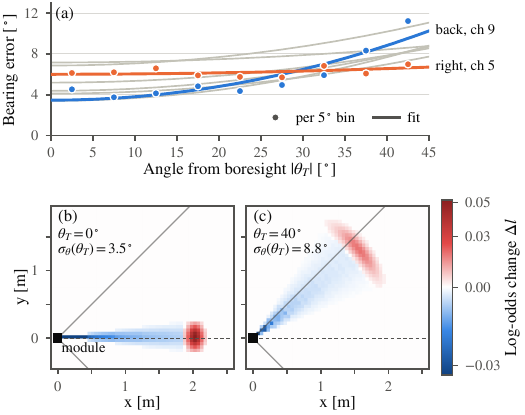}%
}{%
\fbox{\parbox[c][7.0cm][c]{0.9\columnwidth}{\centering Placeholder}}%
}
\caption{Angle-dependent arc width. (a) Standard deviation of the bearing error per $5^\circ$ bin of the true angle, with the fitted uncertainty $\sigma_\theta(\theta_T)$, for all eight (receiver, channel) pairs. Two are highlighted. (b), (c) Log-odds change caused by one detection at the same range, at $0^\circ$ and near the edge of the \acrshort{fov}. The wide arc carries the same total evidence as the narrow one and spreads it over more cells.}
\label{fig:sensor_model}
\end{figure}

Each radar measurement yields either the strongest peak after the direct path that passes the filters of Section~\ref{subsec:detection_pipeline}, or no detection if none passes. Retaining only the strongest peak suppresses later multipath ghosts and keeps the sensor model simple, and only detections within $5$\,m are used. The front-end runs in $0.5$\,s steps, buffering detections over each step and inserting them from the latest odometry pose into Cartographer-style submaps~\cite{google_cartographer}. Each submap covers $15\times15$\,m at $0.05$\,m resolution and spans $5$\,s with a $2$\,s overlap, creating a new submap node every $3$\,s. Each cell stores the log-odds $l$ of being occupied, allowing evidence from successive detections to be accumulated by addition. To prevent overconfidence, the model clamps $l$ to $[-4,4]$, corresponding to occupancy probabilities of $1.8\,\%$ and $98.2\,\%$. As illustrated in Fig.~\ref{fig:sensor_model}b, each measurement updates the grid in three ways: a detection increases the log-odds around the target and decreases them in the free-space cone between the receiver and the reflection arc using base strength $l_{\mathrm{occ}}$, whereas a measurement with no detection decreases them slightly across the entire radar \gls{fov}.

Because the reflection position is uncertain, a detection at range $r$ and bearing $\theta$ distributes positive evidence across an arc-shaped patch of cells. Each cell $c$ in the arc receives a positive log-odds update shown in~\eqref{eq:arc}.
\begin{equation}
\Delta l_c^{+} = \kappa_{\mathrm{norm}}\, c_{\mathrm{SNR}}\, l_{\mathrm{occ}}\, w_c . 
\label{eq:arc}
\end{equation}
Here, $\kappa_{\mathrm{norm}}$ is a normalization factor defined in~\eqref{eq:arc_norm}, $c_{\mathrm{SNR}} = \min(1, \mathrm{SNR}/25)$ is a detection confidence factor that reduces the update for weaker reflections below $25$\,dB in~\eqref{eq:snr}, and $l_{\mathrm{occ}}=0.035$ sets the base update strength, to which performance is insensitive as shown in Section~\ref{subsec:sensitivity}. Finally, the spatial weight $w_c \in \, ]0,1]$ assigns more evidence to cells close to the estimated reflection than to cells farther away:
\begin{equation}
w_c = \exp\!\left(-\frac{(r_c-r)^2}{2\sigma_r^2}-\frac{(\theta_c-\theta)^2}{2\sigma_\theta(\theta_T)^2}\right),
\label{eq:arc_weight}
\end{equation}
where $r_c$ and $\theta_c$ are the range and bearing of cell $c$ relative to the receiver, and $\sigma_r$ and $\sigma_\theta(\theta_T)$ are the calibrated range and angle-dependent bearing uncertainties from~Section~\ref{subsec:detection_pipeline}. Thus, $c_\mathrm{SNR}$ reflects how likely a peak originates from a real object, whereas $\sigma_r$ and $\sigma_\theta(\theta_T)$ capture spatial uncertainty and set the size of the arc rather than the strength of the evidence.

To prevent wider uncertainty arcs from adding more total evidence simply because they cover more cells, the normalization factor $\kappa_{\mathrm{norm}}$ scales~\eqref{eq:arc} by
\begin{equation}
\kappa_{\mathrm{norm}} = \frac{\sum_c w_c^{\mathrm{ref}}}{\sum_c w_c},
\label{eq:arc_norm}
\end{equation}
where $w_c^{\mathrm{ref}}$ evaluates~\eqref{eq:arc_weight} using the constant per-pair standard deviation $\sigma_\theta$. As illustrated in Fig.~\ref{fig:sensor_model}b,c, a detection therefore contributes the same total evidence at any bearing, with wider arcs spread over more cells.


\subsection{Loop Closure}
\label{subsec:loop_closure}
Each sealed submap becomes a pose-graph node that is tested for loop closures against older nodes. The process consists of four stages: selecting candidate pairs using pose-graph uncertainty, aggregating neighboring submaps into local maps, aligning the local maps via correlative search, and validating the alignment before adding a loop closure edge.

\textbf{Candidate Selection:} For the current node $i$, we consider every node $j$ that is at least $15$ nodes older. From the joint marginal covariance of the pose graph, we obtain the uncertainty of their relative pose and define a search window $W_{ij}$ spanning three standard deviations in both position and heading, capped to bound computational cost. Node $j$ is selected as a candidate only if its graph-estimated position lies within the translational extent of $W_{ij}$. This temporal and spatial gating avoids testing distant nodes; however, drift exceeding the cap cannot be recovered (Section~\ref{subsec:limits_and_runtime}).

\textbf{Local-Map Aggregation:} A single $5$\,s submap contains too few detections to reliably constrain an alignment. Using longer submaps would provide more detections, but at the cost of fewer pose-graph nodes and greater internal odometry drift. Instead, for each candidate pair, we build a local map around both node $i$ and node $j$ by fusing each node's submap with its four immediate neighbors on either side, using the current pose-graph estimates in the respective node frame.

\textbf{Correlative Alignment:} We adapt the correlative scan matching of Olson~\cite{olson2009correlative}, which evaluates every pose in a search window by scoring query points against a precomputed lookup table. Because individual \gls{uwb} scans suffer from multipath ghosts and false detections, we instead match the two local maps of accumulated occupancy evidence. Each candidate relative pose $T$ within $W_{ij}$ is scored by
\begin{equation}
s(T) = \frac{\sum_c x_A(c)^2\, x_B(T\,c)}{\sum_c x_A(c)^2}, \qquad x = 2p-1,
\label{eq:lc_score}
\end{equation}
where $x_A$ and $x_B$ are the centered occupancies of the two local maps. Each cell of $A$ is weighted by its evidence certainty $x_A^2$, unknown cells ($p=0.5$) contribute nothing, and free cells in $B$ penalize the alignment. Following~\cite{olson2009correlative}, we first evaluate $W_{ij}$ on a coarse max-pooled grid and then refine the five highest-scoring coarse poses at full resolution.

\begin{figure}[t]
\centering
\IfFileExists{images/lc_score_fields.pdf}{%
\includegraphics[width=\columnwidth]{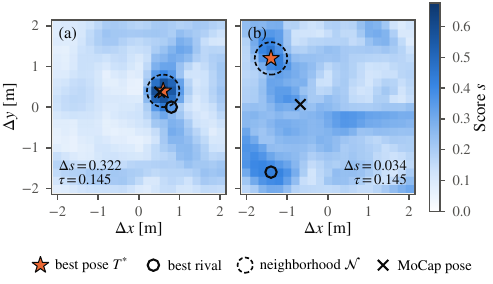}%
}{%
\fbox{\parbox[c][4.5cm][c]{0.9\columnwidth}{\centering Placeholder}}%
}
\caption{Coarse score fields of two loop-closure candidates. (a) A true revisit gives one isolated peak and a large margin $\Delta s$. (b) A wrong alignment: high scores spread along a ridge without a distinct peak, the best rival lies on the same ridge, and the small margin rejects the candidate.}
\label{fig:lc_score_fields}
\end{figure}

\textbf{Validation and Graph Optimization:} The peak score of~\eqref{eq:lc_score} alone is an unreliable acceptance criterion. Parallel walls produce a ridge of nearly equal scores, whereas a true revisit yields a single isolated peak shown in Fig.~\ref{fig:lc_score_fields}. Moreover, the score is bounded by the maximum occupancy in $B$, so its magnitude depends on scene reflectivity as well as alignment quality. Because both effects influence rival alignments similarly, we require the best pose $T^{*}$ to exceed the best competing pose outside a neighborhood $\mathcal{N}(T^{*})$ of $0.40$\,m and $20^\circ$ by a minimum margin $\tau$:
\begin{equation}
\Delta s = s(T^{*}) - \max_{T \notin \mathcal{N}(T^{*})} s(T) \;\geq\; \tau.
\label{eq:lc_margin}
\end{equation}

As a second check, the alignment must agree with the pose-graph heading estimate, since an incorrect rotation propagates to all subsequent nodes. A match is therefore rejected if its rotation deviates from the graph estimate by more than three standard deviations of the relative heading.

Among all validated candidates for node $i$, only the one with the largest margin $\Delta s$ in~\eqref{eq:lc_margin} is added as a loop-closure edge. Its relative pose is taken from the fine search, and its information matrix is derived from the spread of evaluated poses around $T^{*}$. A Huber kernel (threshold $1.345$) limits the influence of any remaining outliers, and GTSAM~\cite{gtsam} re-optimizes the pose graph after each accepted closure.

\section{Experiments and Results}
\label{sec:results_and_discussion}

\subsection{Experimental Setup}
\label{subsec:experimental_setup}

\begin{figure}[t]
    \centering
    \includegraphics[width=\columnwidth]{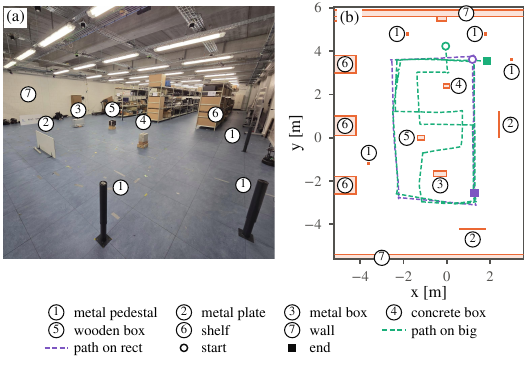}
    \caption{Test area. (a) Photograph. (b) Layout with the object outlines measured by \acrshort{mocap} and the \acrshort{mocap} paths of the robot on \texttt{rect} and \texttt{big}. The numbers mark the same object types in both panels.}
    \label{fig:experimental_layout}
\end{figure}

We evaluate the system on two recordings with \gls{mocap} ground truth: the $214$\,s recording \texttt{rect} and the $454$\,s recording \texttt{big}. Fig.~\ref{fig:experimental_layout} shows the indoor test area, containing metal pedestals, metal plates, metal, concrete, and wooden boxes, shelves, and walls for both trajectories.

The TurtleBot4 base estimates odometry from wheel encoders, an \gls{imu}, and an optical-flow sensor, whose scale we correct by a factor of $1.05$ against \gls{mocap}. Because this odometry drifts little over our lab recordings and optical flow would itself degrade in smoke or low light, we inject noise into the recorded odometry using two noise models scaled by a severity $k$, where $k=0$ denotes the unmodified odometry. White wheel noise adds zero-mean Gaussian noise with standard deviation $0.005\,k\,\sqrt{|\Delta d|}$ to the travel $\Delta d$ (in meters) of each wheel, yielding heading and position standard deviations of $5.5^\circ$ and $0.55$\,m after $10$\,m at $k=1$. \gls{imu} drift adds a heading-rate bias of $0.009\,k\,^\circ/\mathrm{s}$, with a random sign per seed, and a random walk of this bias of $0.003\,k\,^\circ/\mathrm{s}/\sqrt{\mathrm{s}}$. Its error therefore grows with elapsed time rather than traveled distance. Both noise models are calibrated to produce the same mean maximum position drift on \texttt{big} ($0.96$\,m at $k=1$ over 30 seeds). We evaluate severities 1--6 using 15 seeds each and run severity~0 once. Because \texttt{rect} is much shorter, \gls{imu} drift reaches only $0.37$\,m at $k=1$, compared with $0.78$\,m for white wheel noise. This makes it a weaker test for loop closure. We therefore evaluate \gls{imu} drift only on \texttt{big}.

To quantify the added value of per-reflection \gls{aoa}, we compare the proposed placement with odometry only and with two range-only placements of the same detections. The \emph{Boresight-point} baseline places each detection at its measured range along the receiver's central axis, while the \emph{\gls{fov}-arc} baseline distributes the reflection evidence across the receiver's $90^\circ$ \gls{fov}. As an optical reference, we also build a 2D LiDAR map with \texttt{slam\_toolbox}~\cite{slam_toolbox} at severity~0.

We report the \gls{ate} after rigid alignment, the map $F_1$-score at $0.15$\,m for occupied cells with $p \ge 0.9$, the Chamfer distance, and loop-closure precision. Both map metrics are evaluated against the \gls{mocap} object outlines. A closure is counted as correct if its estimated relative pose is within $0.30$\,m and $15^\circ$ of \gls{mocap}. A revisit occurs when \gls{mocap} places a node at least $15$ nodes older within $1.0$\,m. Pose-graph odometry edges use the $0.5$\,s odometry error variances calibrated against \gls{mocap} for each run, summed over the six front-end steps spanning $3$\,s between consecutive nodes. Across seeds at a given severity, the resulting standard deviations vary by at most $1.1\%$ in position and $3.4\%$ in heading, capturing the nominal noise level rather than run-specific drift. The search window of Section~\ref{subsec:loop_closure} uses a default translational cap of $2.0$\,m on \texttt{big}, covering $98.9\%$ of revisits at severity 3. On \texttt{rect}, because all revisits occur in the final quarter after a long travel without loop closures, we increase the cap to $4.0$\,m to maintain comparable coverage. The peak-margin threshold in~\eqref{eq:lc_margin} is set to $\tau=0.145$.

\subsection{Odometry Noise Sweep}
\label{subsec:severity_sweep}

\begin{figure}[t]
    \centering
    \includegraphics[width=\columnwidth]{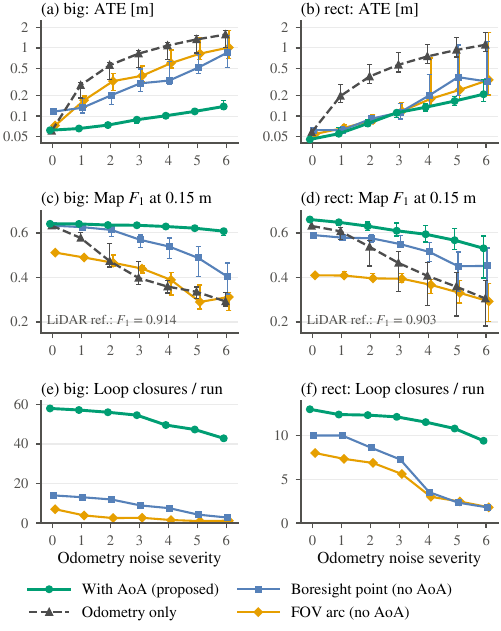}
    \caption{Results over odometry noise severities 0 to 6 on \texttt{big} in the left column and \texttt{rect} in the right column, median and \acrfull{iqr} over 15 seeds: (a), (b) \acrshort{ate}, (c), (d) map $F_1$ at $0.15$\,m, (e), (f) mean number of accepted loop closures per run, for per-reflection \acrshort{aoa}, the two range-only placements, and odometry only.}
    \label{fig:main_sweep_ablation}
\end{figure}
Fig.~\ref{fig:main_sweep_ablation} shows the white wheel noise results at severities~0 to~6, with and without loop closure. On \texttt{big}, the median \gls{ate} of odometry only grows almost linearly with severity, from $0.061$\,m to $1.562$\,m. With loop closure, the median \gls{ate} rises only from $0.062$\,m to $0.138$\,m, and no run exceeds $1$\,m. Fig.~\ref{fig:teaser}b shows the median run at severity~3. Map quality follows the same trend: with loop closure, the $F_1$-score stays between $0.61$ and $0.64$ across all severities, whereas without it, it drops from $0.63$ to $0.29$. As the noise increases from severity~1 to~6, the matcher accepts fewer closures per run, dropping from $57$ to $43$, and precision decreases from $100\,\%$ to $94.5\,\%$. For comparison, the LiDAR reference reaches an $F_1$-score of $0.914$ on \texttt{big} and $0.903$ on \texttt{rect}. Even at severity~0, where the \gls{ate} is only $0.062$\,m, the radar maps remain well below this reference. This gap stems from radar sensing rather than trajectory error: $1$\,ns \gls{cir} sampling limits range accuracy, and the $5^\circ$--$8^\circ$ \gls{aoa} error spreads a detection at $3$\,m over about $0.3$\,m.

On the shorter \texttt{rect} recording, loop closure lowers the median \gls{ate} at every severity, from $1.107$\,m to $0.209$\,m at severity~6. Precision remains at $100\,\%$ up to severity~3 and drops to $90.1\,\%$ at severity~6. Only one run on \texttt{rect} exceeds $1$\,m, in which all four accepted closures are wrong. Overall, loop closure is less effective on \texttt{rect} than on \texttt{big}. Because each accepted closure removes part of the accumulated drift and leaves less error for subsequent matches, the back-end performs best when revisits occur frequently, as on \texttt{big}. On \texttt{rect}, revisits are both rare and late. Only $18$ of its $71$ nodes revisit an earlier location, compared to $63$ of $150$ on \texttt{big}, and all occur in the final quarter of the recording. By that point, the accumulated odometry error between revisited nodes is larger, placing the true alignment further from the odometric estimate and making drift recovery harder.

\subsection{Impact of Per-Reflection \acrshort{aoa}}
\label{subsec:aoa_ablation}

\begin{figure}[t]
    \centering
    \includegraphics[width=\columnwidth]{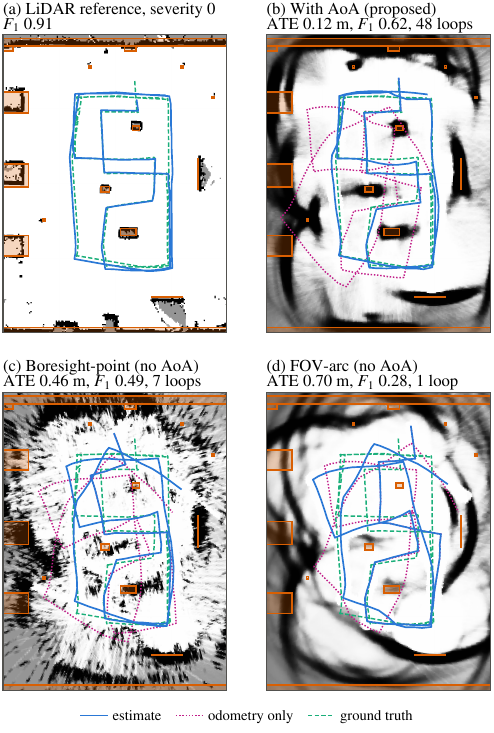}
    \caption{Final occupancy maps on \texttt{big} at severity~5 in the \acrshort{mocap} frame, with the estimated trajectory, the odometry, and the ground truth. (a) LiDAR reference with \texttt{slam\_toolbox} at severity~0. (b) Per-reflection \acrshort{aoa}. (c) Boresight-point. (d) \acrshort{fov}-arc. Orange: object outlines measured by \acrshort{mocap}.}
    \label{fig:aoa_maps_big_s5}
\end{figure}

The two range-only baselines use the same total evidence per detection and the same acceptance threshold as per-reflection \gls{aoa}. Without \gls{aoa}, the \gls{fov} gate on the phase difference is skipped, allowing about $10\,\%$ more peaks to pass. Figs.~\ref{fig:main_sweep_ablation} and~\ref{fig:aoa_maps_big_s5} summarize the results.

To separate the map quality from the trajectory, we first build the maps on the \gls{mocap} poses. On \texttt{rect}, \gls{aoa} yields the most accurate map, with an $F_1$-score of $0.642$ and a Chamfer distance of $0.221$\,m, compared to $0.551$ and $0.282$\,m for the \emph{Boresight-point} and $0.404$ and $0.577$\,m for the \emph{\gls{fov}-arc}. On \texttt{big}, the boresight-point slightly outperforms \gls{aoa}, achieving an $F_1$-score of $0.632$ and a Chamfer distance of $0.191$\,m, versus $0.622$ and $0.203$\,m for \gls{aoa} and $0.496$ and $0.324$\,m for the \gls{fov}-arc. On \texttt{big}, dense multi-view coverage lets free-space updates clear off-boresight errors in the global map, while boresight-point keeps $10\,\%$ more detections without lateral \gls{aoa} spread. In short local maps, however, these errors persist and break cross-directional alignment, so \gls{aoa}'s gain on \texttt{big} comes from loop closure.

\begin{figure*}[t]
    \centering
    \includegraphics[width=\textwidth]{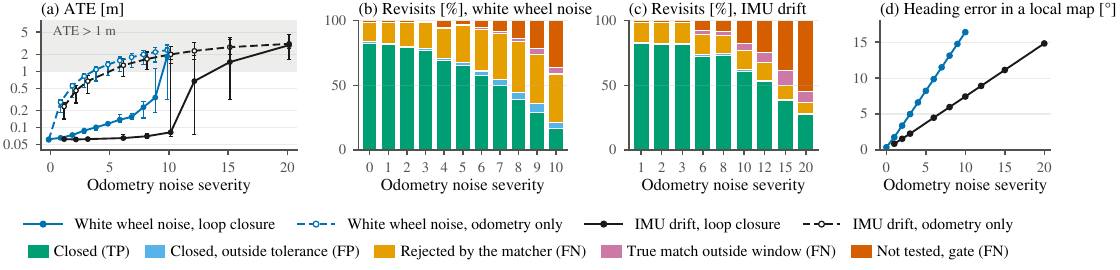}
    \caption{Failure modes on \texttt{big} under white wheel noise and \acrshort{imu} drift, with 15 seeds per severity. (a) Median \acrshort{ate} and \acrshort{iqr} with and without loop closure. (b), (c) Outcome of each revisit. (d) Median heading error inside one local map.}
    \label{fig:noise_window_strip}
\end{figure*}

In full \gls{slam} on \texttt{big}, the matcher finds $4$ to $40$ times fewer closures without \gls{aoa}, causing the trajectory errors to diverge as noise increases. At severity~6, \gls{aoa} maintains a median \gls{ate} of $0.138$\,m with no run exceeding $1$\,m, whereas the boresight-point reaches $0.848$\,m and the \gls{fov}-arc reaches $1.012$\,m, with 6 and 8 runs exceeding $1$\,m, respectively. Map $F_1$-scores follow the same order: $0.61$, $0.40$, and $0.31$. Fig.~\ref{fig:aoa_maps_big_s5} shows a representative run at severity~5: \gls{aoa} accepts $48$ closures with $100\,\%$ precision, compared to $7$ for the boresight-point and $1$ for the \gls{fov}-arc.

On \texttt{rect}, \gls{aoa} again achieves the highest map $F_1$-score and the most closures, yet up to severity~3 the median \gls{ate} of the three methods differs by only a few centimeters. Because revisits on \texttt{rect} occur in the same direction, as shown in Section~\ref{subsec:metric_vs_topological}, range-only baselines introduce the same systematic error in both passes and local maps still align. On \texttt{big}, however, the robot frequently revisits areas from a different direction, and only \gls{aoa} closes these loops: it accepts an average of $14$ closures per run with a heading difference above $90^\circ$, whereas the range-only baselines close none of them correctly.

\subsection{Metric Versus Topological Loop Closure}
\label{subsec:metric_vs_topological}

\begin{table}[t]
\caption{Metric versus topological loop closure on the same accepted closures, as median and \acrshort{iqr} over severities 0--6.}
\label{tab:lc_edges}
\centering
\scriptsize
\setlength{\tabcolsep}{4pt}
\renewcommand{\arraystretch}{1.2}
\begin{tabular}{@{}lcc@{}}
\toprule
 & \texttt{big} & \texttt{rect} \\
\midrule
Evaluated closures & 4209 & 862 \\
Precision$^{*}$ [\%] & 98.4 & 98.1 \\
\midrule
\multicolumn{3}{@{}l}{\textit{Edge error}} \\
Metric, $e_{\mathrm{trans}}$ [cm] & 6.8 (4.2--10.8) & 5.5 (3.8--7.6) \\
Metric, $e_{\mathrm{rot}}$ [deg] & 2.9 (1.3--5.3) & 1.9 (0.9--4.3) \\
Topological, $e_{\mathrm{trans}}$ [cm] & 52.2 (30.9--71.8) & 40.5 (27.0--54.4) \\
Topological, $e_{\mathrm{rot}}$ [deg] & 11.6 (3.5--98.5) & 1.5 (1.0--2.2) \\
\midrule
\multicolumn{3}{@{}l}{\textit{\acrshort{ate} [m]}} \\
Odometry only & 0.756 (0.411--1.191) & 0.648 (0.366--0.977) \\
Metric loop closure & \textbf{0.090} (0.072--0.116) & \textbf{0.140} (0.075--0.236) \\
Topological loop closure & 0.458 (0.348--0.696) & 0.198 (0.135--0.334) \\
\bottomrule
\multicolumn{3}{@{}p{0.98\columnwidth}@{}}{\vspace{-2pt}\footnotesize $^{*}$Share of evaluated closures within $0.30$\,m and $15^\circ$ of the ground truth.}
\end{tabular}
\end{table}

Across all $5071$ evaluated closures pooled over both recordings, loop-closure precision reaches $98.4\,\%$. The correlative matcher recovers the relative pose between revisits with a pooled median error of $6.5$\,cm and $2.7^\circ$, close to the $5$\,cm grid resolution. Table~\ref{tab:lc_edges} reports the per-recording breakdown. During a revisit, the two nodes rarely share the exact same pose. Their true positions are typically about $50$\,cm apart, and their headings can differ substantially when the robot approaches from a different direction. A topological loop closure~\cite{biomimetic_slam,takeuchi_localization_2015} only detects that a location has been revisited and constrains the two poses to coincide. Doing so pulls the nodes together across this spatial offset and forces their headings to match.

To quantify the impact on trajectory accuracy, we re-optimize the pose graph of every run using the same accepted closures, replacing each metric edge with a topological constraint. Because topological closures provide no relative pose measurement, we set their standard deviations to the root-mean-square true offset measured by \gls{mocap}, namely $0.401$\,m and $75.1^\circ$. Holding the accepted closures fixed and using this ground truth covariance both favor the topological baseline, as a real system cannot know the true offset. Even so, Table~\ref{tab:lc_edges} shows a clear degradation. On \texttt{big}, the median \gls{ate} rises from $0.090$\,m to $0.458$\,m, with $12$ runs exceeding $1$\,m compared to none for metric closures. If the metric edge covariance is used instead, the median \gls{ate} on \texttt{big} climbs to $1.233$\,m, worse than the $0.756$\,m of odometry only. On \texttt{rect}, the increase is smaller, from $0.140$\,m to $0.198$\,m, because revisits are traversed in the same direction. Recognizing a revisit is therefore insufficient. Loop closure must also recover the relative pose, particularly when revisiting locations from different directions.

\subsection{Sensitivity, Limits, and Runtime}
\label{subsec:sensitivity}
\label{subsec:limits_and_runtime}

Sweeping $\tau$ from $0.06$ to $0.20$ on both recordings shows that performance remains stable between $0.12$ and $0.16$, which includes our chosen value of $\tau = 0.145$. Only for $\tau \leq 0.08$ do false loop closures cause runs to exceed $1$\,m in \gls{ate}. The base occupancy increment $l_{\mathrm{occ}}$ is also stable between $0.023$ and $0.045$. Across this range, the \gls{ate} varies by about $1.5$\,cm and the map $F_1$-score by about $0.03$. Only below $0.015$ are valid closures lost and false ones accepted.

Fig.~\ref{fig:noise_window_strip} extends the evaluation on \texttt{big} to white wheel noise up to severity~10 and \gls{imu} drift up to severity~20 to isolate the two back-end failure modes. Under white wheel noise, no run exceeds $1$\,m up to severity~6, but beyond that point the median \gls{ate} grows to $1.85$\,m at severity~10 and precision drops to $77\,\%$. As shown in Fig.~\ref{fig:noise_window_strip}b,d, white wheel noise degrades the matcher first by distorting the trajectory inside each local map, preventing revisited local maps from alignment. The median heading error within a local map reaches $9.9^\circ$ at severity~6 and $16.4^\circ$ at~10, where only $11\,\%$ of the true matches inside the search window still pass the margin threshold.

In contrast, Fig.~\ref{fig:noise_window_strip}d shows that \gls{imu} drift distorts the local maps far less, yielding $4.5^\circ$ of internal heading error versus $9.9^\circ$ at severity~6. Precision remains above $97\,\%$ across all severities, and the median \gls{ate} stays below $0.09$\,m up to severity~10. Instead, as shown in Fig.~\ref{fig:noise_window_strip}c, \gls{imu} drift fails at the search window first. Large heading offsets push the true revisit pose outside the capped window of Section~\ref{subsec:loop_closure}, leaving $64\,\%$ of revisits unclosed at severity~20.

The system is implemented in Python, using Numba for the grid kernels and correlative search, and runs on a single AMD Ryzen~7 8845HS laptop CPU. Each $0.5$\,s front-end step takes about $65$\,ms, and the loop-closure check executed every $3$\,s averages $0.2$\,s on \texttt{rect} and $0.4$\,s on \texttt{big}. Overall, the pipeline processes recordings roughly three times faster than real time.

\section{Conclusion}
\label{sec:conclusion}
We presented an anchorless robotic \gls{slam} system that achieves globally consistent mapping using only onboard, off-the-shelf IEEE~802.15.4z \gls{uwb} transceivers. Per-reflection AoA supports probabilistic occupancy mapping, while correlative submap alignment provides metric loop-closure constraints for pose-graph optimization. Across multi-seed odometry noise sweeps evaluated against \gls{mocap}, per-reflection \gls{aoa} yields substantially more metric loop closures than range-only baselines, achieving a median relative-pose error of $6.5$\,cm and $2.7^\circ$. These closures bound trajectory and map error where odometry only and range-only baselines drift, and consistently outperform topological closures on the same revisits.

The main limitations are the capped search window under large unclosed drift, particularly when revisits are rare and late, and local map distortion under severe white wheel noise. In addition, the maps remain less sharp than LiDAR due to $1$\,ns \gls{cir} sampling and \gls{aoa} uncertainty, and our evaluation is limited to one indoor \gls{mocap} space with synthetically degraded odometry. Despite these limitations, combining per-reflection \gls{aoa} with metric loop closure enables globally consistent anchorless \gls{slam} with off-the-shelf \gls{uwb} transceivers under substantial odometry drift.


\addtolength{\textheight}{-12cm}   




\bibliographystyle{IEEEtran}
\bibliography{IEEEabrv, references}

\end{document}